\documentclass[runningheads]{llncs}
\usepackage[T1]{fontenc}
\usepackage{graphicx}
\usepackage{pifont}
\usepackage{amsmath}
\usepackage{booktabs}
\usepackage{multirow}
\usepackage{xcolor}
\usepackage{bm}
\usepackage{wrapfig}
\usepackage{caption}
\usepackage{hyperref}   
\usepackage{fontawesome5} 

\begin{document}
\title{AHEAD: Association Hypergraph Enhanced Adaptive Dual-pathway Reasoning for Temporal Knowledge Graph Extrapolation}
\titlerunning{AHEAD}
\author{
    Wenlong Liu\inst{1} \and
    Boyan Liu\inst{1} \and
    Shiqi Fan\inst{1} \and
    Wen Hua\inst{1}\textsuperscript{\faEnvelope}
}
\authorrunning{Liu et al.}
\institute{The Hong Kong Polytechnic University, Hong Kong SAR, China\\
\email{\{wenlong.liu, boyann.liu, comp-shiqi.fan\}@connect.polyu.hk}\\
\email{wency.hua@polyu.edu.hk}}
\maketitle
\footnotetext{\hspace{0pt}\textsuperscript{\faEnvelope} Corresponding author.}

\begin{abstract}
Temporal knowledge graph extrapolation predicts future events from historical snapshots. Existing methods rely on direct historical evidence under the query pattern, overlooking associative signals from semantically or behaviorally related relations that can also reveal latent tendencies, especially when direct historical context is limited. To exploit such associative evidence, we propose AHEAD, an Association Hypergraph Enhanced Adaptive Dual-pathway model for TKG extrapolation. AHEAD encodes recent entity-level behavioral profiles via a Local-context Encoder and aggregates full history evidence via a Global-context Encoder. An Association Hypergraph enhances the Global-context Encoder with subject-aware supplementary events and hypergraph-guided attention biases to calibrate their contributions. A Distillation-driven Hypergraph Updater further keeps the association structure adaptive by feeding reliable local relation co-occurrence signals back to continuously update the hypergraph. Experiments on three ICEWS benchmarks show that AHEAD consistently outperforms competitive baselines.

\end{abstract}

\section{Introduction}

Temporal knowledge graphs (TKGs) organize real-world facts as time-stamped events, capturing how relationships between entities evolve over time. TKG extrapolation aims to infer missing future facts from historical snapshots observed before a target timestamp. Unlike static knowledge graph completion, this task requires models to capture not only structural dependencies, but also temporal regularities that govern how events emerge, persist, disappear, and recur. Such capability is essential for a wide range of time-sensitive applications, including event forecasting, policy analysis, and risk monitoring.

Existing TKG extrapolation methods can be broadly categorized according to the temporal scope of historical evidence they exploit. Local-context approaches~\cite{Re-GCN_Li2021,CEN_Li2022} focus on a short window of recent snapshots, thereby capturing fine-grained entity evolution and short-term behavioral changes. However, their restricted temporal horizon makes it difficult to model recurrent patterns that only emerge over longer histories. In contrast, global-context approaches~\cite{Jin2020,CyGNet_zhu2021,CENET_Xu2023} leverage the full historical record to mine repetitive or periodic event patterns, but they may be less sensitive to recent context-specific dynamics. To combine these complementary signals, recent hybrid methods~\cite{TiRGN_Li2022,RPC_Liang2023,LogCL_Chen2024,HisRES_Zhang2025} jointly model local and global histories and integrate them through mechanisms such as gating, contrastive alignment, or self-gating.

Despite these advances, most existing methods still organize historical evidence primarily around query-aligned or recurrent patterns, such as recent entity evolution, full-history recurrence, or query-related subgraphs, overlooking associative signals latent in the broader event space. In practice, events under semantically or behaviorally related relations can reveal complementary aspects of a subject's behavioral tendency that direct historical matching alone fails to capture. For example, even if a subject has not previously participated in a target relation such as \emph{Threaten}, its recent interactions under related relations such as \emph{Reject} or \emph{Criticize} may reflect a consistent behavioral pattern toward the target event. Such associative evidence is broadly informative across queries, complementing indirect but relevant evidence even when sufficient direct historical records are available, and becomes especially critical when such records are scarce.

However, exploiting associative evidence is non-trivial and raises two key challenges. First, associative evidence should be retrieved in a query- and subject-aware manner. Relations that are generally correlated with the target relation may not be informative for a specific subject, and indiscriminately incorporating all co-occurring events can introduce substantial noise into the reasoning process. Therefore, a model should identify which heterogeneous events are truly relevant to the current query and calibrate their contributions during evidence aggregation. Second, event associations are temporally evolving. The dependencies among relations may change as new interactions emerge, old patterns fade, and the subject's behavioral context shifts over time. Association structures built only from static co-occurrence statistics can thus become misaligned with the current reasoning context. These challenges call for a framework that can retrieve subject-aware associative evidence, distinguish useful supplementary signals from noise, and adaptively update the underlying association structure.

To address these challenges, we propose AHEAD, an \textbf{A}ssociation \textbf{H}ypergraph \textbf{E}nhanced \textbf{A}daptive \textbf{D}ual-pathway model for TKG extrapolation. AHEAD follows a dual-pathway architecture, where a local pathway models recent entity-level behavioral profiles and a global pathway aggregates long-range event-level evidence. To explicitly capture event associations, AHEAD constructs an association hypergraph where relations serve as nodes and edges encode their weighted co-occurrence patterns over shared entities. For each query, AHEAD retrieves associated relations from the hypergraph conditioned on both the query relation and the subject's historical relational behavior, and injects the corresponding events into the Global-context Encoder as supplementary evidence. A hypergraph-guided attention bias further distinguishes the relevance of each supplementary event from that of directly related events, ensuring associative evidence enriches rather than disrupts the reasoning process. Furthermore, AHEAD introduces a Distillation-driven Hypergraph Updater, which selects informative queries according to local confidence, global uncertainty, and local--global distributional divergence, and feeds reliable local association signals back to the hypergraph. In this way, AHEAD exploits both direct historical evidence and associative event evidence, while keeping the association structure adaptive over time.

Our contributions are summarized as follows:
\begin{itemize}
    \item We identify subject-aware associative evidence among heterogeneous events as a complementary signal to direct historical evidence for TKG extrapolation.

    \item We propose AHEAD, which constructs an association hypergraph to capture latent inter-event associations, and enhances the Global-context Encoder with subject-aware supplementary events retrieved from the association hypergraph, with hypergraph-guided attention biases calibrating their contributions alongside direct historical evidence.

    \item
    We develop a Distillation-driven Hypergraph Updater that continuously updates the association structure by feeding reliable local relation co-occurrence signals back to update the hypergraph, keeping it temporally adaptive. 
    
    \item
    Experiments on three ICEWS benchmarks verify the effectiveness of AHEAD and its key components.
\end{itemize}

\section{Related Work}
Existing TKG extrapolation methods can be broadly categorized into three paradigms based on the temporal scope of historical evidence they exploit.

\textbf{Local-context methods.} Local-context methods focus on modeling entity evolution within recent snapshots. RE-GCN~\cite{Re-GCN_Li2021} recurrently models KG sequences to learn evolutionary entity and relation representations. CEN~\cite{CEN_Li2022} extends this with a length-aware CNN and curriculum learning to handle variable history lengths. GHT~\cite{GHT_Sun2022} advances toward continuous-time modeling via dual Transformer variants capturing intra-snapshot structures and inter-snapshot temporal evolution. RETIA~\cite{RETIA_Liu2023} further enables parallel entity-relation co-evolution through twin-interact aggregation and hyperrelation representations.

\textbf{Global-context methods.} Global-context methods exploit full historical records to capture recurrent event patterns. CyGNet~\cite{CyGNet_zhu2021} pioneers this paradigm with a copy-generate framework that builds a full historical entity vocabulary for recurrent event reasoning. HisMatch~\cite{HiSMatch_Li2022} improves upon this via structural semantic matching over sampled historical subgraphs with dual encoders. CENET~\cite{CENET_Xu2023} further enhances generalization to unseen events via dual-path contrastive learning. TempValid~\cite{TempValid_Huang2024} explicitly incorporates temporal confidence via a time function, while NADEx~\cite{NADEx_Gan2026} shifts from discriminative to generative learning, reconstructing object embeddings via Transformer denoisers with cosine alignment regularization.

\textbf{Local \& Global-context fusion methods.} 
Local-global fusion methods combine complementary temporal signals from both contexts. TiRGN~\cite{TiRGN_Li2022} establishes this paradigm via dual branches with a local recurrent graph encoder and a global historical encoder fused through time-aware gating. RPC~\cite{RPC_Liang2023} captures local structural correlations and global periodicity via relational and periodic correspondence units. LogCL~\cite{LogCL_Chen2024} further enhances fusion with entity attention and contrastive learning. CognTKE~\cite{CognTKE_Chen2025} implements global shallow rule mining and local deep multi-hop reasoning with a rule-based decoder inspired by dual process cognitive theory. HisRES~\cite{HisRES_Zhang2025} captures intra-snapshot interactions and query-related history via a multi-granularity local encoder and a relevance-based global encoder with self-gating fusion.

\section{Method}

\subsection{Model Overview}
\begin{figure}
\includegraphics[width=\textwidth]{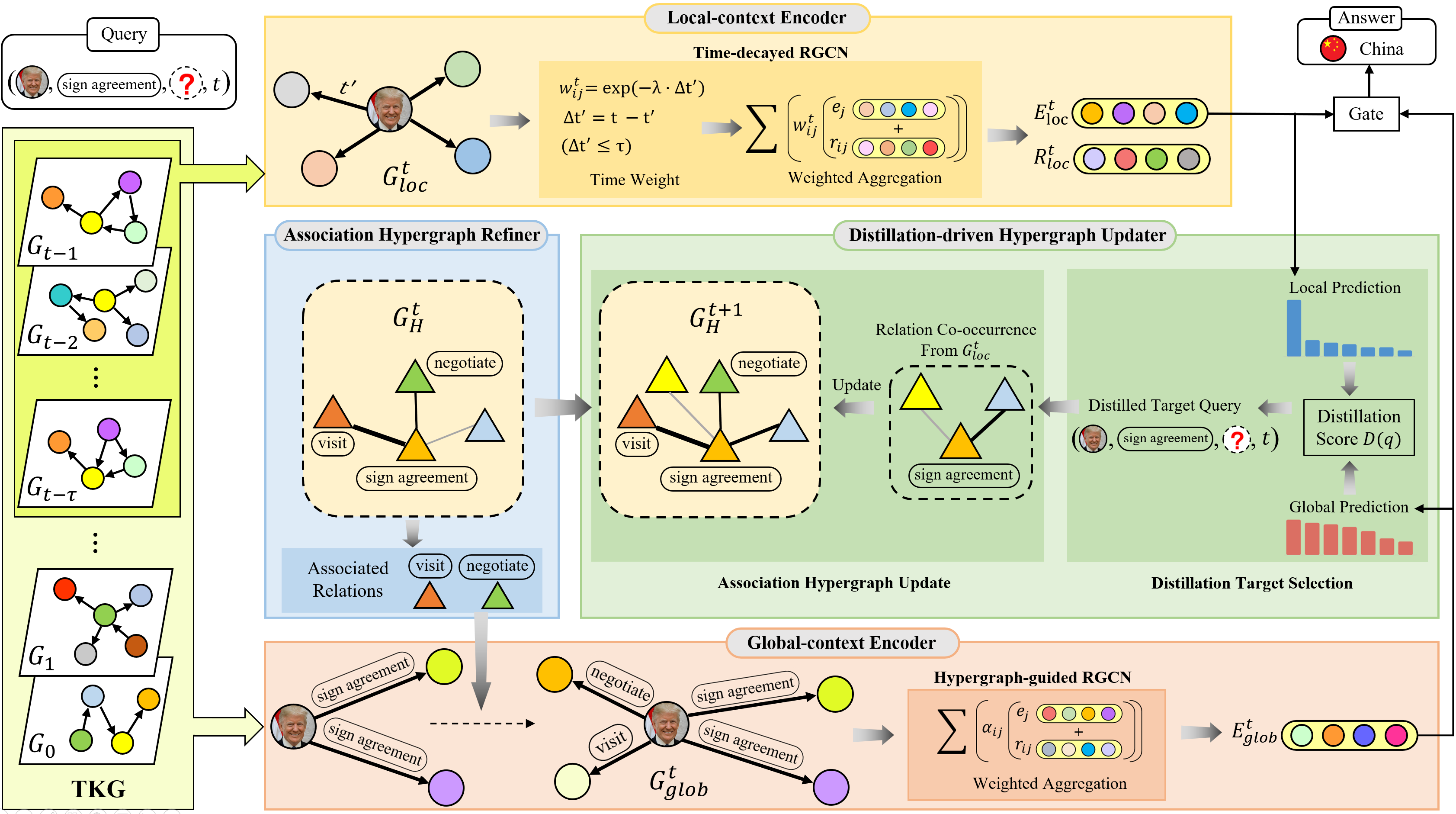}
\caption{An illustration of AHEAD model architecture} \label{fig1}
\end{figure}

The overview of AHEAD is depicted in Fig.~\ref{fig1}, which follows encoder-decoder architecture and consists of four key modules: i) Local-context Encoder models the subject's behavioral profile within recent snapshots, ii) Global-context Encoder aggregates evidence from the full history, with the two fused for prediction; iii) Association Hypergraph Refiner, which injects latent inter-event associations into the global pathway via retrieved supplementary events and attention bias weighted by event-level relevance; iv) Distillation-driven Hypergraph Updater that extracts informative signals from the local pathway and fuses them into the association hypergraph, allowing the association structure to evolve across snapshots.

\subsection{Dual-Pathway Reasoning}
Our model reasons over two complementary sources of historical evidence. The local-context encoder captures entity-level behavioral profiles by modeling how each subject has evolved across recent snapshots. The global-context encoder aggregates event-level evidence from the complete historical records. The outputs of both encoders are adaptively fused via a learned gate and fed into the decoder for prediction.

\subsubsection{Local-context Encoder.} 
For a query $(s, r_q, ?, t)$, we construct a local graph $\mathcal{G}_{\mathrm{loc}}^{t} = \{(s, r', o', t') \mid \ t' \in [t-\tau,\ t-1]\}$ by collecting all events in which subject $s$ participates within the recent $\tau$ snapshots.
We encode $\mathcal{G}_{\mathrm{loc}}^{t}$ with a time-decayed RGCN:
\begin{equation}
w_{ij}^t = \exp(-\lambda \cdot (t - t')), \qquad \mathbf{e}_i^{(l+1)} = \frac{\sum_{j \in \mathcal{N}(i)} w_{ij}^t \cdot W^{(l)}(\mathbf{e}_j^{(l)} + \mathbf{r}_{ij}^{(l)})}{\sum_{j \in \mathcal{N}(i)} w_{ij}^t},
\end{equation}
where each edge is accompanied with a time weight $w_{ij}^t$ calculated via a learnable decay coefficient $\lambda$, $\mathcal{N}(i)$ is the set of neighboring nodes of entity $i$. In $l$-th layer of time-decayed RGCN, $\mathbf{e}_j^{(l)}$ is the entity embedding of node $j$  and $\mathbf{r}_{ij}^{(l)}$ is the relation embedding of relation between node $i$ and node $j$. The snapshot representations are further evolved across time through a Gated Recurrent Unit (GRU):
\begin{equation}
\mathbf{E}_{\mathrm{loc}}^{t} = \text{GRU}_e(\mathbf{E}_{agg}^{t},\ \mathbf{E}_{\mathrm{loc}}^{t-1}), \qquad
\mathbf{R}_{\mathrm{loc}}^{t} = \text{GRU}_r(\mathbf{R}_{agg}^{t},\ pooling(\mathbf{E}_{rel}^{t-1})),
\end{equation} 
where $\mathbf{E}_{agg}^{t}$ and $\mathbf{R}_{agg}^{t}$ are the entity embeddings and relation embeddings of the last layer of the time-decayed RGCN, and $pooling(\mathbf{E}_{rel}^{t-1})$ denotes the mean pooling operation of entity embeddings over all entities involved in each relation within snapshot $G^{t-1}$.
The GRU unit progressively fuses the representation of the current snapshot with the previous one, producing an entity-level behavioral profile $\mathbf{E}_{\mathrm{loc}}^{t}$ and relation representation $\mathbf{R}_{\mathrm{loc}}^{t}$ 
that reflect the subject's recent interactive behavior.

\subsubsection{Global-context Encoder.}
For each query $(s, r_q, ?, t)$, we construct a global graph $\mathcal{G}_{\mathrm{glob}}^{t}$ with directly related events $(s, r_q, o', t')$ and supplementary events $(s, r^*, o', t')$ suggested by association hypergraph. A hypergraph-guided RGCN aggregates neighborhood information on $\mathcal{G}_{\mathrm{glob}}^{t}$:
\begin{equation}
\alpha_{ij} = \mathrm{softmax}_{j}(\mathrm{\sigma}\!\bigl({W}_p([\mathbf{e}_i \,\|\, \mathbf{r_{ij}} \,\|\, \mathbf{e}_j])\bigr) + b_{ij}), \qquad \mathbf E_{\mathrm{glob}}^{t} = \sum_{j\in \mathcal{N}(i)}  \alpha_{ij}\,\phi(\mathbf{e}_j,\, \mathbf{r_{ij}}),
\end{equation}
where the attention weight $\alpha_{ij}$ is obtained by incorporating attention bias $b_{ij}$ illustrated in Sec. 3.3, $\sigma$ is the LeakyReLU activation function, ${W}_p$ is learnable projection matrices, and $\phi(\mathbf{e}_j, \mathbf{r_{ij}})$ is convolution operation over the embedding of neighbor entities and relations from $\mathbf{E}_{\mathrm{loc}}^{t}$ and $\mathbf{R}_{\mathrm{loc}}^{t}$. The output entity representation $\mathbf{E}_{\mathrm{glob}}^{t}$ encodes long-range event-level evidence for each candidate entity. 

\subsubsection{Gated Fusion.} The local and global embeddings are then adaptively combined via a learned gate $g$ for final prediction, where ${W}_g$ is a learnable parameter. The fused representation $\mathbf{E}^t_{\text{final}}$ is passed to the decoder to output entity prediction scores.
\begin{equation}
g = \sigma({W}_g \cdot \mathbf{E}_{\mathrm{glob}}^{t}), \qquad \mathbf{E}^t_{\text{final}} = g \cdot
\mathbf{E}_{\mathrm{glob}}^{t} + (1 - g) \mathbf{E}_{\mathrm{loc}}^{t}.
\end{equation}

\subsection{Association Hypergraph Refiner}
The two encoders in Sec. 3.2 reason over explicit historical events, relying on the exact events based on the query pattern $(s, r_q)$. They ignore latent inter-event associations, which are a complementary signal that implies relevance between events sharing a subject but differing in relation, and can be used as supplementary evidence. We model this signal as an association hypergraph ${G}_{\mathcal{H}}$, whose nodes are relations and edges encode the co-occurrence pattern of relations sharing entities. The association hypergraph refiner enhances the global graph in two ways: (1) suggesting associated relations $r^{*}$ to introduce supplementary edges $(s, r^{*}, o', t')$ into $\mathcal{G}_{\mathrm{glob}}^{t}$, (2) and providing attention bias for each edge that calibrates the model's reliance on each supplementary edge.
\subsubsection{Association Hypergraph Construction.}
Following existing works for building relational graphs~\cite{MaKEr_Chen2022,RETIA_Liu2023}, we build ${G}_{\mathcal{H}}$, where the relational nodes correspond to relations in the original graph and the edges connect relation nodes that share entities. Each edge is weighted by the positive pointwise mutual information (PPMI) between the two relations under their entity-sharing pattern:
\begin{equation}
\text{PPMI}(r_i, r_j) = \max\!\Bigl(0,\; \log\tfrac{p(r_i, r_j)}{p(r_i)\,p(r_j)}\Bigr)
\end{equation}
where $p(r_i, r_j)$ is the probability that $r_i$ and $r_j$ co-occur via the shared entity, and $p(r_i)$, $p(r_j)$ are their individual occurrence probabilities. $\text{PPMI}(r_i, r_j)$ quantifies the degree to which the co-occurrence frequency of $r_i$ and $r_j$ exceeds the expectation under statistical independence, with negative values clipped to zero. Each relational node is initialized with a semantic embedding derived from a pretrained language model, giving ${G}_{\mathcal{H}}$ a meaningful initial representation.

\subsubsection{Subject Context Conditioned Relation Selection.} 
Given a query $(s, r_q, ?, t)$, we select relations $r^*$ that are associatively close to $r_q$ and add their corresponding events $(s, r^*, o', t')$ as supplementary edges into the global graph. To make this selection subject-aware, we compute a subject context vector $c_s$ that jointly encodes the query relation and the subject's historical relation profile $z_s$:
\begin{equation}
c_s = \text{MLP}\left([\bm{R}_{emb}(r_q) \,\|\, z_s]\right), \qquad z_s = \frac{1}{|\mathcal{R}s|} \sum \limits_{r \in \mathcal{R}_s} \bm{R}_{emb}(r),
\end{equation}
where $\bm{R}_{emb}(r_q)$ is the hypergraph embedding of the query relation $r_q$, and $z_s$ is the mean of hypergraph embeddings over all relations in $\mathcal{R}_s$, which are the relations that $s$ has ever involved in history. Intuitively, $z_s$ encodes the relations that characterize the historical activities of $s$, and $c_s$ combines $z_s$ with the specific query relation $r_q$. The top-$K$ associated relations $r^{*}$ are selected as $\mathcal{R^{*}}$ by cosine similarity between $c_s$ and all candidate relation embeddings:
\begin{equation}
\mathcal{R^{*}} = \text{top-}K\!\left\{\cos(\mathbf{c}_s,\ \bm{R}_{emb}(r')) \mid r' \in \mathcal{R},\ r' \neq r_q\right\}.
\end{equation}
All historical events of the form $(s, r^*, o', t')$ are added to $\mathcal{G}_{\mathrm{glob}}^{t}$ as supplementary events, alongside the original edges from directly related events $(s, r_q, o', t')$.

\subsubsection{Hypergraph-guided Attention Bias.}
After constructing $\mathcal{G}_{\mathrm{glob}}^{t}$ with both directly related events and supplementary events, the global encoder should distinguish between them, where directly related events provide direct historical evidence and supplementary events offer indirect historical evidence. We encode this distinction as an attention bias added into the graph attention computation. For an edge from entity i to entity j with relation $r$, the attention bias is computed as:
\begin{equation}
b_{ij} = \gamma \cdot 
\begin{cases} 
1, & \text{if } r = r_q \\
\cos\left(\mathbf{e}_s + \bm{R}_{emb}(r),\ \mathbf{e}_s + \bm{R}_{emb}(r_q)\right), & \text{if } r \neq r_q
\end{cases},
\end{equation}
where $\mathbf{e}_s$ is the entity embedding of subject $s$, $\bm{R}_{emb}(r)$ is the hypergraph embeddings of $r$, which can be query relation $r_q$ or supplemented relation $r^*$, and $\gamma$ is a learnable scalar. The cosine similarity measures whether $r^*$ and $r_q$ lead to similar entity-relation compositions given a specific subject. The attention bias $b_{ij}$ is exactly the bias incorporated into the attention weight $\alpha_{ij}$ in Sec. 3.2. In this way, the global-context encoder takes the indirect but relevant evidence into consideration precisely when direct historical evidence is sparse, without disturbing the contribution of directly related events.

\subsection{Distillation-driven Hypergraph Updater}
The association hypergraph constructed from the full training set provides a static global prior. However, relation co-occurrence patterns may shift over time, such as new co-occurrences emerging while old patterns become less relevant. To keep the association hypergraph adaptive, we propose a distillation-driven hypergraph updater that continuously updates the association hypergraph by extracting local relation co-occurrences from reliable predictions and consolidating them into the edge weights of the association hypergraph.
\subsubsection{Distillation Target Selection.} Distillation aims to extract valuable information from the predictions of the queries. Not every prediction carries reliable information for updating the association hypergraph. An ideal distillation target query should satisfy two conditions: (1) the local-context encoder produces a confident prediction, indicating that the query subject's recent snapshots contain clear and discriminative evidence; and (2) the global-context encoder remains uncertain, indicating that such evidence has not yet been captured by the hypergraph-enhanced global graph. To operationalize this intuition, we compute a distillation score $D(q)$ for each query $q$ that jointly measures the confidence of each pathway via the entropy of its prediction distribution and the disagreement between the two pathways via Kullback-Leibler (KL) divergence. 

For query $q$, let $S_{local}(q)$ be the predicted scores over all candidate entities, and convert them into probability distributions $P_{local}(q) = \text{softmax}(S_{local}(q))$. To measure the confidence of the local pathway’s prediction, we calculate the local pathway's uncertainty via normalized entropy:
\begin{equation}
H_{local}(q) = -\frac{1}{\log |\mathcal{E}|} \sum_{e \in \mathcal{E}} P_{local}(e \mid q) \log P_{local}(e \mid q),
\end{equation}
where $\mathcal{E}$ is the set of candidate entities and $P_{local}(e \mid q)$ is the predicted socre of candidate entity $e$ from local pathway. Low entropy indicates that the local pathway provides high confidence in the response to this query, while high entropy suggests high uncertainty regarding the query. Similarly, we obtain probability distributions $P_{global}(e \mid q)$ via softmax on $S_{global}(q)$ and compute the global pathway's entropy $H_{global}(q)$. To quantify the information gain from the local pathway to the global pathway, we calculate the Kullback-Leibler (KL) divergence:
\begin{equation}
\text{KL}(P_{local}(q) \| P_{global}(q)) = \sum_{e \in \mathcal{E}} P_{local}(e \mid q) \log \frac{P_{local}(e \mid q)}{P_{global}(e \mid q)}.
\end{equation}
A large KL indicates that the global pathway's probability distribution differs markedly from the local pathway's, indicating high information gain from the local pathway to the global pathway. We combine these signals into a distillation score:
\begin{equation}
D(q) = (1 - H_{local}(q)) \cdot H_{global}(q) \cdot \text{KL}(P_{local}(q) \| P_{global}(q)).
\end{equation}
Only queries that simultaneously satisfy high local confidence, high global uncertainty, and high information gain have a higher probability of being selected as distillation targets. Finally, we select the top-$\rho$ fraction of queries according to their distillability score $D(q)$ in each snapshot as distillation targets $\mathcal{Q}_{\text{distill}}$.

\subsubsection{Association Hypergraph Update.}
For each selected query $(s, r_q, ?, t)$ in $\mathcal{Q}_{\text{distill}}$, we retrieve its recent local history to find the relations co-occurring with $r_q$ through a shared subject entity. Specifically, we collect all distinct relations $r_{dist}$ that appear in the local graph involving the same subject $s$. This signal reveals which relation pairs are associated through the subject's recent behavior. We accumulate the counts of the co-occurrence between $r_q$ and $r_{dist}$ across all selected queries, which are converted into PPMI weights in the same way as the association hypergraph's edge weights. The PPMI weight is fused with the base weight of the hypergraph via an adaptive weighted combination. The per-edge fusion coefficient $\beta_{ij}$ between relation pair $(i,j)$ is determined by the ratio of distilled weight to base weight. Let $w_{\text{base}, ij}$ be the base weight and $w_{\text{dist}, ij}$ be the PPMI weight computed from distilled relation co-occurrences. The merged weight $w_{ij}$ is:
\begin{equation}
\beta_{ij} = \frac{n_{\text{dist}, ij}}{n_{\text{base}, ij} + n_{\text{dist}, ij}}, \qquad
w_{ij} = (1 - \beta_{ij}) \cdot w_{\text{base}, ij} + \beta_{ij} \cdot w_{\text{dist}, ij},
\end{equation}
where $n_{\text{base}, ij}$ is a learnable scalar constrained to be positive to ensure numerical stability in the denominator, and $n_{\text{dist}, ij}$ is the actual distilled co-occurrence count accumulated from distilled relation pairs. Controlled by $n_{\text{dist}, ij}$, smaller values make the association hypergraph more resistant to distillation updates, while larger values make distillation weights more influential. This adaptive weighting allows the influence of distilled evidence to grow naturally as more distilled evidence is accumulated.

With edge weights updated on the association hypergraph, we further update the association hypergraph embedding to reflect the updated edge weights via the designed Hypergraph Relation GAT (HyperGAT), which incorporates edge weights directly into the attention score:

\begin{equation}
a_{ij} = \text{LeakyReLU}\big(\Theta [W \mathbf{h}_i \parallel W \mathbf{h}_j] + \gamma_H \cdot \log(1 + w_{ij}) \big),
\end{equation}
where $\mathbf{h}_i$ and $\mathbf{h}_j$ denote the embedding of relation node $i$ and $j$, $\Theta$ is learnable attention vectors, $W$ is learnable projection matrices,  and $\gamma_H$ is learnable scalar controlling the influence of edge weights on attention by integrating updated weight $w_{ij}$ into attention score. The updated embedding $\bm{R}_{emb}^{agg}(i)$ for relation node $i$ aggregates messages from neighborhood nodes $\mathcal{N}(i)$ of relation node $i$ on association hypergraph ${G}_{\mathcal{H}}$:
\begin{equation}
\bm{R}_{emb}^{agg}(i) = \bm{R}_{emb}(i) + \sum_{j \in \mathcal{N}(i)} a_{ij} \cdot \bm{R}_{emb}(j).
\end{equation}

\section{Experiments}
\subsection{Experiment Setting}

We evaluate our method on three temporal knowledge graph benchmarks from the Integrated Crisis Early Warning System (ICEWS), namely ICEWS14s, ICEWS18, and ICEWS05-15, following the standard extrapolation protocols. The detailed statistics of these datasets are summarized in Table~\ref{tab:dataset_stats}. 

To comprehensively verify the effectiveness and robustness of AHEAD, we adopt Mean Reciprocal Rank (MRR), Hits@1, Hits@3, and Hits@10 as our evaluation metrics. We compare AHEAD against fourteen baselines, which are broadly categorized into three groups: local-context methods (RE-GCN~\cite{Re-GCN_Li2021}, CEN~\cite{CEN_Li2022}, GHT~\cite{GHT_Sun2022}, RETIA~\cite{RETIA_Liu2023}), global-context methods (CyGNet~\cite{CyGNet_zhu2021}, HiSMatch~\cite{HiSMatch_Li2022}, CENET~\cite{CENET_Xu2023}, TempValid~\cite{TempValid_Huang2024}, NADEx~\cite{NADEx_Gan2026}), and local \& global-context fusion methods (TiRGN~\cite{TiRGN_Li2022}, RPC~\cite{RPC_Liang2023}, LogCL~\cite{LogCL_Chen2024}, CognTKE~\cite{CognTKE_Chen2025}, HisRES~\cite{HisRES_Zhang2025}).

\begin{table*}[ht]
\centering
\caption{Statistics of ICEWS14s, ICEWS18 and ICEWS05-15}
\fontsize{6}{12}\selectfont
\setlength{\tabcolsep}{1.5pt} 
\begin{tabular}{lccccccc} 
\toprule
Dataset       & Entities & Relations & Training Facts & Validation Facts & Testing Facts & Timestamps & Time granularity \\
\midrule
ICEWS14s      & 7,128    & 230       & 74,845         & 8,514            & 7,371         & 365        & 24 hours         \\
ICEWS18       & 23,033   & 256       & 373,018        & 45,995           & 49,545        & 304        & 24 hours         \\
ICEWS05-15    & 10,488   & 251       & 368,868        & 46,302           & 46,159        & 4,017      & 24 hours         \\
\bottomrule
\end{tabular}
\label{tab:dataset_stats}
\end{table*}

\subsection{Main Results}
Table~\ref{Table_main_result} reports the main results. AHEAD consistently outperforms all local-context baselines by a large margin, with MRR gains exceeding 9 points on ICEWS14s and ICEWS05-15, confirming that short-term entity profiles alone are insufficient for accurate reasoning. Among global-context methods, AHEAD surpasses the strongest baseline NADEx on most metrics, with the sole exception of Hits@3 on ICEWS18 (43.56 vs. 45.12), where NADEx's diffusion-based generation favors broader mid-ranked recall. Compared with local-global fusion baselines, AHEAD achieves the best performance in most cases, with a notable MRR gain over HisRES on ICEWS14s (52.20 vs. 50.48), demonstrating the effectiveness of the association hypergraph. The improvement is comparatively modest on ICEWS05-15, which we attribute to its 11-year span, the longest among all benchmarks. The hypergraph is dominated by long-range stable co-occurrence statistics that are difficult to update with distilled recent signals, suggesting the distillation mechanism is less effective on long-term datasets.

\begin{table*}[ht]
\centering
\caption{TKG entity extrapolation results on ICEWS14s, ICEWS18 and ICEWS05-15. The results of MRR and Hits@1/3/10 are multiplied by
100. The best results among all models are in bold and the second best results among all models are underlined.}
\fontsize{6}{12}\selectfont
\setlength{\tabcolsep}{1.5pt} 
\begin{tabular}{lcccccccccccc} 
\toprule
\multirow{2}{*}{Methods}    & \multicolumn{4}{c}{ICEWS14s}               & \multicolumn{4}{c}{ICEWS18}               & \multicolumn{4}{c}{ICEWS05-15} \\
\cmidrule(lr){2-5} \cmidrule(lr){6-9} \cmidrule(lr){10-13}
                            & MRR   & H@1   & H@3   & H@10  & MRR   & H@1   & H@3   & H@10  & MRR   & H@1   & H@3   & H@10 \\ 
\midrule
RE-GCN 
& 40.39 & 30.66 & 44.96 & 59.21 & 30.58 & 21.01 & 34.34 & 48.75 & 48.03 & 37.33 & 53.85 & 68.27 \\
CEN 
& 42.20 & 32.08 & 47.46 & 61.31 & 31.50 & 21.70 & 35.44 & 50.59 & 46.84 & 36.38 & 52.45 & 67.01 \\
GHT 
& -     & -     & -     & -     & 28.38 & 18.78 & 32.01 & 47.27 & 42.90 & 31.76 & 48.77 & 64.64 \\
RETIA 
& 42.76 & 32.28 & 47.77 & 62.75 & 32.43 & 22.23 & 36.48 & 52.94 & 47.26 & 36.64 & 52.90 & 67.76 \\
\midrule
CyGNet 
& 39.86 & 30.11 & 44.02 & 58.21 & 29.78 & 19.73 & 32.55 & 48.46 & 40.42 & 29.44 & 46.06 & 61.60 \\
HiSMatch 
& 46.42 & 35.91 & 51.63 & 66.84 & 33.99 & 23.91 & 37.90 & 53.94 & 52.85 & 42.01 & 59.05 & 73.28 \\
CENET 
& 39.02 & 29.62 & 43.23 & 57.49 & 27.85 & 18.15 & 31.63 & 46.98 & 41.95 & 32.17 & 46.93 & 60.43 \\
TempValid 
& 45.78 & 35.50 & 51.34 & 65.06 & 33.50 & 23.91 & 37.89 & 52.33 & 50.31 & 39.46 & 56.71 & 70.55 \\
NADEx 
& 49.03 & 39.45 & \underline{57.48} & 70.55 & 36.84 & \underline{27.58} & \textbf{45.12} & \underline{60.58} & 52.17 & 43.38 & 60.75 & 71.93 \\
\midrule
TiRGN 
& 44.75 & 34.26 & 50.17 & 65.28 & 33.66 & 23.19 & 37.99 & 54.22 & 50.04 & 39.25 & 56.13 & 70.71 \\
RPC 
& -     & -     & -     & -     & 34.91 & 24.34 & 38.74 & 55.89 & 51.14 & 39.47 & 57.11 & 71.75 \\
LogCL 
& 48.87 & 37.76 & 54.71 & 70.26 & 35.67 & 24.53 & 40.32 & 57.74 & 57.04 & 46.07 & 63.72 & 77.87 \\
CognTKE 
& 46.06 & 36.49 & 51.11 & 64.49 & 35.24 & 25.21 & 39.93 & 54.71 & 53.13 & 42.62 & 59.42 & 72.70 \\
HisRES 
& \underline{50.48} & \underline{39.57} & 56.65 & \underline{71.09} & \underline{37.69} & 26.46 & 42.75 & 59.70 & \underline{59.07} & \underline{48.62} & \underline{65.66} & \underline{78.48} \\
\midrule
\textbf{AHEAD} 
& \textbf{52.20} & \textbf{41.41} & \textbf{58.21} & \textbf{72.71} 
& \textbf{38.90} & \textbf{27.62} &\underline{43.56} & \textbf{60.71} 
& \textbf{59.51}     & \textbf{48.83}     & \textbf{66.21}     & \textbf{79.40} \\
\bottomrule
\end{tabular}
\label{Table_main_result}
\end{table*}

\subsection{Ablation Study}
To investigate the impact of different encoders and components within AHEAD, as well as the superiority of proposed distillation mechanism, we evaluate five variants of AHEAD on ICEWS14s and ICEWS18 as representative datasets, including (1) w/o Local Graph: remove the local-context encoder; (2) w/o Global Graph: remove the global-context encoder; (3) w/o Hypergraph: remove the entire association hypergraph module; (4) w/o Distillation: remove the distillation mechanism; and (5) w/o Attn bias from Hyper: remove the hypergraph-guided attention bias while remaining the injection of retrieved associated events into global graph. Results are reported in Table.~\ref{Table_ablation_result}.

Removing either the local or the global graph causes the largest performance drop, confirming that the dual-pathway remains the foundation of the model. Specifically for the variant without the global pathway, MRR drops by 6.84 on ICEWS14s and 8.55 on ICEWS18, which is the most severe reduction. This makes sense, because the global graph is also where the association hypergraph operates. Once the global graph is removed, both the event-level evidence and the latent inter-event associations are eliminated.

In addition, removing the entire association hypergraph causes a smaller but still substantial drop, with MRR reducing by 2.11 on ICEWS14s and 2.22 on ICEWS18. This variant retains the full dual-pathway reasoning and differs from AHEAD only in the absence of supplementary associative events and hypergraph-guided attention bias. Thus, the declined results reflect the contribution of modeling latent inter-event associations.

We note that removing distillation and removing the attention bias lead to smaller reductions on both datasets, with the attention bias contributing slightly more. This makes sense since distillation only refines the associations on the hypergraph structure, whereas the attention bias directly influences the aggregation of the supplementary events on the global graph, distinguishing relevant signals from noise. The two remain complementary, one supplying the associative history evidence and the other ensuring they are exploited properly.

\begin{table*}[ht]
\centering
\caption{Ablation Study on ICEWS14s and ICEWS18.}
\fontsize{6}{12}\selectfont
\setlength{\tabcolsep}{1.5pt} 
\begin{tabular}{lcccccccc} 
\toprule
\multirow{2}{*}{Methods}    & \multicolumn{4}{c}{ICEWS14s}               & \multicolumn{4}{c}{ICEWS18} \\
\cmidrule(lr){2-5} \cmidrule(lr){6-9}
                            & MRR   & H@1   & H@3   & H@10  & MRR   & H@1   & H@3   & H@10  \\ 
\midrule
w/o Local Graph  
& 46.83 & 36.47 & 52.14 & 66.72 & 31.84 & 22.38 & 36.71 & 52.93\\
w/o Global Graph
& 45.34 & 34.84 & 50.48     & 65.46 & 30.35 & 19.56 & 34.02 & 51.59\\
w/o Hypergraph
& 50.07     & 38.91     & 56.22     & 71.35     & 36.68 & 24.68 & 41.79 & 58.81\\
w/o Distillation
& 50.84     & 39.64     & 56.82     & 71.84     & 37.07 & 25.42 & 42.37 & 59.82\\
w/o Attn bias from Hyper
& 50.52     & 39.24     & 56.93     & 71.63     & 36.90 & 25.23 & 42.18 & 59.51\\
\midrule
\textbf{AHEAD} 
& \textbf{52.20} & \textbf{41.41} & \textbf{58.21} & \textbf{72.71} 
& \textbf{38.90} & \textbf{27.62} &\textbf{43.56} & \textbf{60.71} \\
\bottomrule
\end{tabular}
\label{Table_ablation_result}
\end{table*}

\begin{figure}
\includegraphics[width=\textwidth]{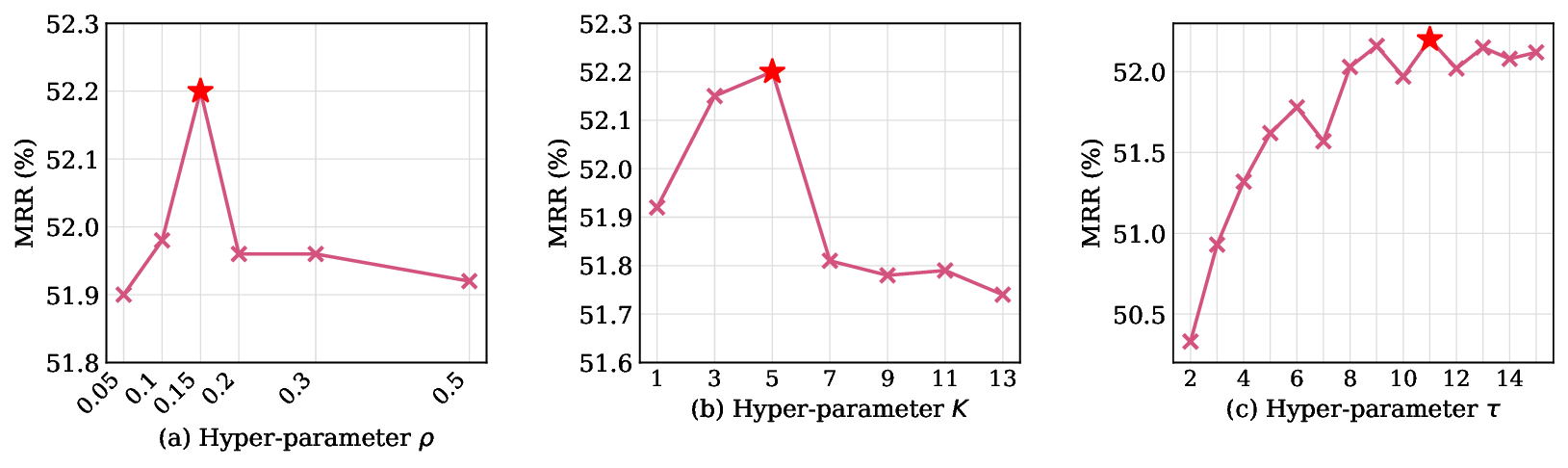}
\caption{The influence of different hyper-parameter settings on ICEWS14s. The red pentastar represents the maximal MRR.} \label{fig2}
\end{figure}

\subsection{Sensitivity Analysis}
\subsubsection{Distillation Ratio $\rho$.}
As shown in Fig.~\ref{fig2} (a), MRR achieves the highest value at $\rho{=}0.15$. A small $\rho$ selects too few distillation targets to meaningfully update the hypergraph, while a large $\rho$ includes queries with low distillability scores, introducing noisy that dilute the informative signal. Across this wide range of $\rho$, MRR stays confined to a narrow band, indicating that AHEAD is robust to distillation ratio $\rho$.

\subsubsection{Association Retrieval Size $K$.}
As displayed in Fig.~\ref{fig2} (b), rising from $K{=}1$ (51.92), the performance peaks at $K{=}5$ (MRR=52.20), and then declines steadily. This pattern reflects a trade-off in the retrieved relations $r^*$, where a very small $K$ retrieves too few associated relations to supply meaningful supplementary evidence, while a large $K$ starts admitting weakly associated relations into the global graph. Although the hypergraph-guided attention bias downweights these less relevant edges, plenty of low-relevance supplementary events still add aggregate noise.
\subsubsection{Local History Length $\tau$.}
In Fig.~\ref{fig2} (c), MRR peaks at $\tau{=}11$ (52.20), then fluctuates within a narrow band between 52.0 and 52.2 for $\tau \geq 11$. The initial rise confirms that a longer recent window allows the local-context encoder to capture a more complete behavioral profile of the query subject, which also provides a more reliable basis for the distillation mechanism to identify informative queries. The plateau beyond $\tau{=}11$ suggests that once the local history length is long enough to capture a subject's recent behavior, further extension mostly reintroduces outdated interactions with noise.


\subsection{Case Study}
\begin{figure}
\includegraphics[width=\textwidth]{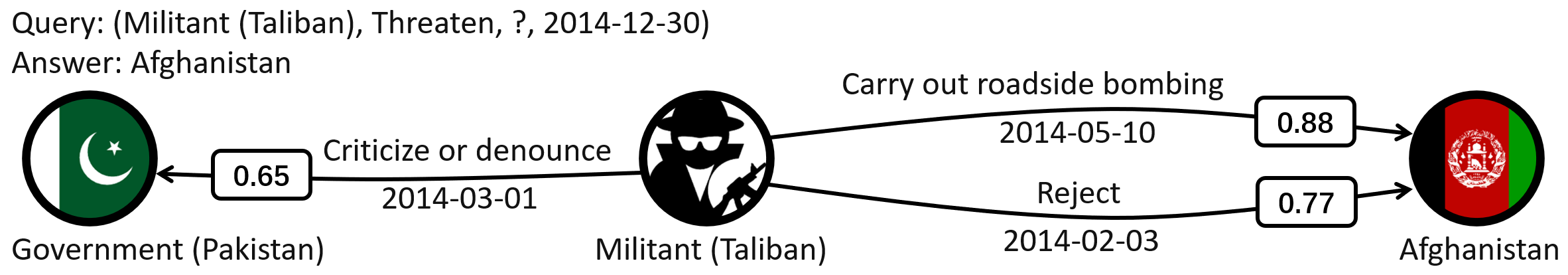}
\caption{Illustration of supplementary associated events with attention scores} \label{fig3}
\end{figure}

Fig.~\ref{fig3} and Table.~\ref{tab:case_study} present a representative case explaining the advantage of AHEAD. The query (Militant (Taliban), Threaten, ?, 2014-12-30) has no direct historical precedent, making this a particularly challenging instance for evidence-based reasoning. The local-only model predicts \textit{Professor (Afghanistan)}, reflecting that recent snapshot interactions of \textit{Militant (Taliban)} are dominated by civilian events. The global-only model predicts \textit{Citizen (India)}, as without local context the global encoder emphasizes co-occurrence patterns unrelated to the query. Combining both pathways, the prediction is \textit{Government (Pakistan)}, which is the most frequent object associated with the subject. The strongest baseline HisRES, predicts \textit{Afghan National Army}, a plausible but incorrect answer that reflects its reliance on military context without associative reasoning across relations.

In AHEAD, the hypergraph retrieves three associated relations: \textit{Carry out roadside bombing}, \textit{Reject}, and \textit{Criticize or denounce}. The top two relations both correspond to supplementary events targeting \textit{Afghanistan}, injecting strong associative evidence into the global graph. The third retrieved relation points toward \textit{Government (Pakistan)}, but its lower attention score limits its influence on the final ranking. The retrieved relations are semantically coherent with the query, making them informative substitutes for the missing direct historical evidence. Ultimately, AHEAD correctly ranks \textit{Afghanistan} as the top prediction.

\begin{table*}[ht]
\centering
\begin{minipage}[t]{0.48\textwidth}
\vspace*{0pt} 
\centering
\includegraphics[width=\linewidth]{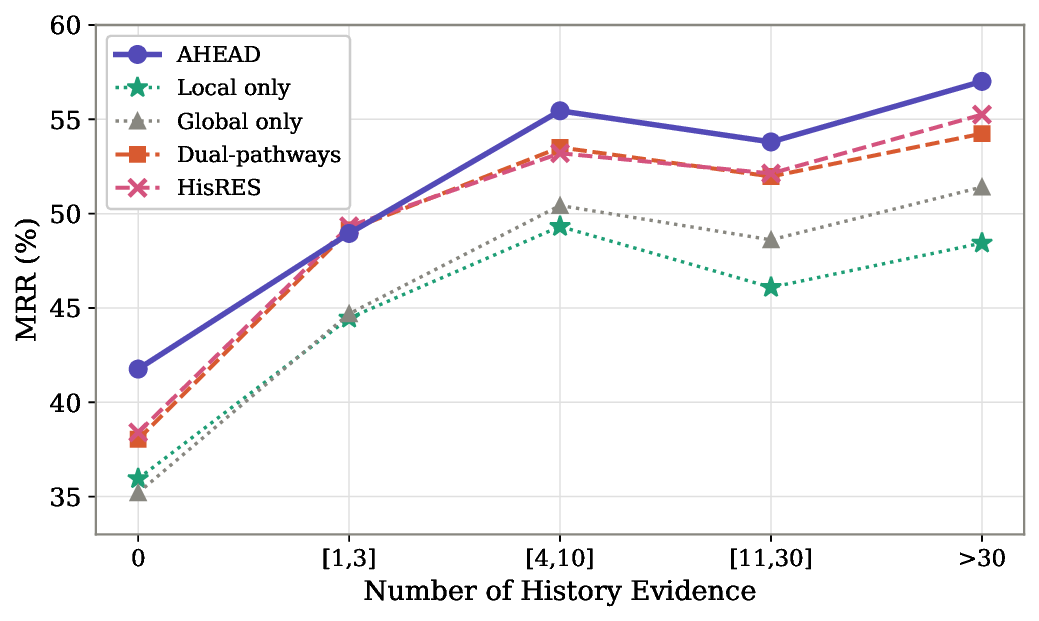}
\captionof{figure}{Performance comparison under varying history sparsity of query on ICEWS14s}
\label{sparsity_bucket}
\end{minipage}
\hfill
\begin{minipage}[t]{0.45\textwidth}
\vspace*{0pt}
\centering
\fontsize{6}{12}\selectfont
\setlength{\tabcolsep}{1.5pt}
\begin{tabular}{lccc}
\toprule
Model      & Prediction & Correct \\
\midrule
Local-only  & Professor (Afghanistan) & \textcolor{red}{\ding{55}} \\
Global-only & Citizen (India) & \textcolor{red}{\ding{55}} \\
Dual-pathways     & Government (Pakistan) & \textcolor{red}{\ding{55}}    \\
HisRES      & Afghan National Army & \textcolor{red}{\ding{55}}     \\
\midrule
AHEAD      & Afghanistan & \textcolor{green}{\ding{52}}    \\
\bottomrule
\end{tabular}
\vspace{8pt}
\caption{Case study of query (Militant (Taliban), Threaten, ?, 2014-12-30)}
\label{tab:case_study}
\end{minipage}
\end{table*}

\subsection{Analysis on History Sparsity of Query}
Fig.~\ref{sparsity_bucket} reports MRR across five buckets defined by the sparsity of history events sharing the same $(s, r)$ with the query. All models improve most sharply as historical evidence grows from zero to moderate levels, then fluctuate at higher counts, suggesting that the benefit of additional historical evidence is most prominent when historical evidence is scarce. AHEAD consistently outperforms all baselines across nearly all buckets. The largest gain over HisRES occurs in the zero-shot bucket (+3.36 MRR), where no direct historical evidence is available, and the association hypergraph supplies the associated evidence through event-level co-occurrence retrieval. Compared with the Dual-pathways baseline, the hypergraph's contribution is also largest in the zero-shot bucket (+3.72 MRR) and remains substantial even when historical evidence is more than 30 (+2.77), indicating that associative events complement indirect historical evidence regardless of history density. The sole exception is the hist [1,3] bucket, where AHEAD trails HisRES by a negligible margin (-0.38). We attribute this to occasional signal conflicts between sparse historical evidence and retrieved associative evidence. The signal from direct historical evidence is so sparse that they are disturbed by the introduced noise from the retrieved associative evidence. We leave finer calibration of this trade-off to future work.

\section{Conclusion}
In this paper, we present AHEAD, an association hypergraph enhanced adaptive dual-pathway framework for temporal knowledge graph extrapolation. To go beyond the conventional reliance on direct historical evidence, AHEAD introduces an association hypergraph that captures latent inter-event associations. Built on a dual-pathway backbone, AHEAD retrieves subject-context-conditioned correlated relations to enrich the global-context encoder with supplementary associative evidence, and injects hypergraph-guided attention biases to calibrate their contributions. To keep the association structure adaptive, we further propose a distillation-driven evolution mechanism that continuously refines hypergraph edge weights using reliable signals extracted from local-global prediction discrepancies. Extensive experiments on three ICEWS benchmarks demonstrate that AHEAD consistently outperforms competitive baselines, with particularly notable gains in history-sparse queries where direct historical evidence is scarce. We hope AHEAD motivates future work to explore richer forms of associative evidence for temporal knowledge graph reasoning.



%
%
%

\end{document}